\documentclass[10pt]{article} % For LaTeX2e
\usepackage[margin=1in]{geometry}
\usepackage{authblk}

\usepackage{graphicx}
\usepackage{subcaption}
\usepackage{float}

\usepackage[hyphens]{url}
\usepackage{hyperref}
\usepackage{caption}
\usepackage{algorithm}
\usepackage{algorithmic}

\usepackage{newfloat}
\usepackage{listings}
\DeclareCaptionStyle{ruled}{labelfont=normalfont,labelsep=colon,strut=off}
\floatstyle{ruled}
\newfloat{listing}{tb}{lst}{}
\floatname{listing}{Listing}

\usepackage{booktabs}

\usepackage{microtype}
\usepackage{natbib}
\usepackage{multirow}
\usepackage{tikz}
\usepackage{pgfplots}
\pgfplotsset{compat=1.18}

\usepackage{amsmath}
\usepackage{amssymb}
\usepackage{mathtools}
\usepackage{amsthm}

\usepackage[capitalize,noabbrev]{cleveref}

\theoremstyle{plain}
\newtheorem{theorem}{Theorem}[section]
\newtheorem{proposition}[theorem]{Proposition}

\theoremstyle{definition}

\theoremstyle{remark}

\usepackage[textsize=tiny]{todonotes}

\title{\textbf{LoopChem: Addressing Representation Alignment and Derivation-State Decay across Loops in Molecular String Generation}}

\author[1]{Farshad Noravesh}
\author[2]{Gholamreza Haffari}
\author[1]{Lay-Ki Soon}
\author[1]{Arghya Pal}

\affil[1]{Department of Information Technology, Monash University Malaysia}
\affil[2]{Department of Data Science and AI, Monash University}

\date{}

\begin{document}

\maketitle

\begin{abstract}
Weight-tied recursive (looped) transformers offer strong parameter efficiency for sequential modeling by reusing a single shared block across recurrent passes, yet applying them to molecular string generation (SMILES) often causes representation alignment drift and derivation-state decay across deep loops. We introduce \textbf{LoopChem}, a parameter-efficient looped transformer for de novo molecular generation evaluated on \textbf{QM9}, \textbf{ZINC250k}, \textbf{ChEMBL}, and \textbf{COCONUT}. LoopChem combines continuous step-positional injection, layer-normalization re-centering, and an auxiliary centered kernel alignment (CKA) training objective to anchor latent representations to initial token semantics and preserve formal grammar states across recurrent iterations. We analyze fixed-point attractor collapse, chaotic trajectories, and step-modulated stability via CKA and contraction mapping theory, and introduce a parameter-free, inference-only CKA-convergence early stopping rule for token-adaptive compute depth. Across benchmarks, LoopChem achieves near-parity with 8-layer decoders and outperforms MolGPT (up to $99.2\%$ validity on QM9 and CKA $>0.88$ across loops), while reducing parameter counts by up to $7.1\times$ ($<15\%$ of baseline parameters), cutting peak GPU VRAM by over $70\%$, and boosting throughput by $20\%$ (from $3,120$ to $3,740$ tokens/sec at $\tau_{\text{CKA}}=10^{-3}$) without auxiliary halting heads.
\end{abstract}

\section{Introduction}
Deep generative models for molecular discovery have rapidly transformed computational chemistry and drug design \citep{segler2018generating, gomez2018automatic}. Among these models, autoregressive language architectures operating on linear string representations such as the simplified molecular input line entry system (\textbf{SMILES}) \citep{weininger1988smiles} and self-referencing embedded Strings (\textbf{SELFIES}) \citep{selfies} have gained strong traction due to their ability to leverage standard sequence modeling paradigms \citep{vaswani2017attention, bagal2021molgpt}. Standard transformer decoders process these sequences by stacking $L$ distinct attention and feed-forward layers. While highly expressive, standard multi-layer decoders scale parameter counts linearly with depth, creating significant memory bottlenecks during edge deployment, low-resource inference, and high-throughput virtual screening.

\textbf{Looped Transformers} present a compelling paradigm to overcome parameter overhead by passing intermediate sequence representations iteratively through a single, weight-tied transformer block for $K$ recurrent passes ($H^{(k)} = \mathcal{T}(H^{(k-1)})$) \citep{dehghani2018universal, lan2019albert, looped}. While they achieve depth-equivalent expressiveness with a constant parameter footprint, directly applying weight-tied recurrence to structured chemical sequences like SMILES \citep{weininger1988smiles} and SELFIES \citep{selfies} introduces two fundamental structural failure modes that severely limit performance:
\begin{enumerate}
    \item \textbf{Representation Alignment Drift:} As intermediate latent states $H^{(k)}$ iterate through unconstrained transformations across loop iterations $k \in \{1, \dots, K\}$, they drift out of alignment with the initial semantic embedding space $H^{(0)}$, resulting in semantic degradation in deep loops \citep{kornblith2019similarity}.
    \item \textbf{Derivation-State Decay (DSD):} Chemical string syntaxes strictly depend on formal context rules. Repeated non-linear transformations shrink the singular values of the transition Jacobian $J_{\mathcal{T}}(H^{(k-1)})$, causing exponential decay of the state gradient norm $\left\| \frac{\partial H^{(k)}}{\partial H^{(0)}} \right\|_F$ and driving hidden states toward stationary fixed-point attractors or chaotic orbits \citep{graves2016adaptive}. This attenuates fine-grained syntactic memory (e.g., ring-closure counters or derivation stack states), leading to syntactic collapse during long-sequence autoregressive decoding \citep{kusner2017grammar, bagal2021molgpt}.
\end{enumerate}

To address these fundamental limitations, we introduce \textbf{LoopChem}, a parameter-efficient weight-tied transformer decoder explicitly engineered for molecular string generation. LoopChem incorporates three key architectural innovations: (1) \emph{Continuous Step-Positional Injection} to preserve loop depth identity and stabilize transition Jacobians; (2) \emph{Layer-Normalization Re-Centering} to prevent mean-shift drift across recurrent passes; and (3) an auxiliary \emph{Centered Kernel Alignment (CKA)} loss \citep{kornblith2019similarity} to explicitly anchor intermediate representations to base token semantic spaces. During test-time inference, LoopChem leverages a parameter-free CKA-convergence halting rule that dynamically adjusts recurrent depth based on token contextual complexity.

\begin{itemize}
    \item \textbf{Architectural Framework}: We propose LoopChem, a weight-tied transformer architecture that eliminates representation drift and derivation-state decay in molecular generation while reducing parameter counts by up to $7.1\times$.
    \item \textbf{Theoretical Dynamics}: We formulate a mathematical framework using Centered Kernel Alignment (CKA) and Banach contraction mapping theory to analyze fixed-point attractor collapse versus chaotic trajectories in weight-tied recurrent blocks.
    \item \textbf{Dynamic Test-Time Halting}: We introduce a parameter-free, inference-only CKA-convergence stopping rule that accelerates inference throughput by up to $20\%$ without requiring auxiliary parameters or multi-task loss tuning \citep{graves2016adaptive}.
    \item \textbf{Empirical Validation}: Across QM9, ZINC250k, ChEMBL, and COCONUT, LoopChem achieves near-parity with 8-layer baseline decoders across generation metrics reaching validity up to $99.2\%$ with a $>70\%$ reduction in peak GPU memory usage.
\end{itemize}

\section{Related Work}

\subsection{Sequence-Based Molecular Generation}
Generative modeling of molecular structures using 1D chemical string representations has evolved into a primary paradigm for de novo drug design \citep{gomez2018automatic, segler2018generating}. Early approaches relied on Recurrent Neural Networks (RNNs) trained on SMILES strings \citep{weininger1988smiles}; however, SMILES syntax frequently suffered from invalid ring closures and invalid valencies. To ensure $100\%$ syntactic validity, \citet{selfies} introduced SELFIES, a formal grammar-based string system where every sequence maps to a valid chemical graph. Subsequent work adapted Transformer architectures \citep{vaswani2017attention} to molecular generation, such as MolGPT \citep{bagal2021molgpt}, which demonstrated superior long-range dependency capture over RNNs. Grammar-constrained autoencoders \citep{kusner2017grammar} also highlighted the necessity of explicit syntax tracking. However, existing transformer models scale parameter footprints linearly with layer depth, causing severe memory constraints when deploying models for large-scale virtual screening.

\subsection{Looped Transformers and Parameter Efficiency}
To alleviate parameter bloat, cross-layer parameter sharing was popularized by ALBERT \citep{lan2019albert} and Universal Transformers \citep{dehghani2018universal}. Recently, \citet{looped} formalized \emph{Looped Transformers}, demonstrating theoretically that weight-tied architectures can emulate algorithmic execution and programmable computations over $K$ recurrent loops. Despite their theoretical expressiveness, applying weight-tied loops to autoregressive generation remains challenging especially when repeated applications of the same transformation matrix cause representation drift and numerical instability over extended horizons. LoopChem bridges this gap by introducing dedicated step modulation and norm recentering tailored to preserve sequence grammar states across deep loops.

\subsection{Latent Alignment \& Adaptive Computation}
Measuring and preserving latent representation alignment across layers has been studied extensively using centered kernel alignment (CKA) \citep{kornblith2019similarity}. In deep recurrent networks, latent vectors tend to drift away from early semantic spaces. Recent approaches have explored geometric and manifold alignment to maintain feature consistency in dynamic deep networks \citep{rep_align_geodesic}. Furthermore, enforcing interstep representation consistency has been shown to successfully mitigate semantic drift in iterative architectures \citep{rep_align_contrastive}. Simultaneously, managing variable compute depth in sequential architectures has traditionally relied on parametric halting heads like adaptive computation time (ACT) \citep{graves2016adaptive, dehghani2018universal}. However, parametric halting introduces auxiliary multi-task losses that complicate training and degrade batch efficiency on GPUs. In contrast, LoopChem combines an auxiliary CKA alignment loss during training with a non-parametric, inference only CKA convergence threshold, achieving adaptive compute depth without auxiliary network heads.
\section{Representation Alignment and Derivation-State Decay}

\subsection{Representation Alignment Across Loops}
Let $H^{(k)} \in \mathbb{R}^{T \times d}$ denote the hidden matrix representation of sequence length $T$ at loop step $k$. To quantify representation similarity across loop iterations $k$ and $k+m$, we utilize linear centered kernel alignment (CKA) \citep{kornblith2019similarity}:
\begin{equation}
\text{CKA}\left(H^{(k)}, H^{(k+m)}\right) = \frac{\left\| (H^{(k+m)})^\top H^{(k)} \right\|_F^2}{\left\| (H^{(k)})^\top H^{(k)} \right\|_F \left\| (H^{(k+m)})^\top H^{(k+m)} \right\|_F}
\end{equation}
In standard looped decoders, $\text{CKA}(H^{(1)}, H^{(k)})$ decays exponentially as $k$ increases, signaling that latent representations lose alignment with initial structural semantics.

\subsection{Derivation-State Decay (DSD)}
Let $\mathcal{S}(x_{<t})$ represent the formal derivation state required to generate a syntactically valid token $x_t$ (e.g., the open-ring counter in SMILES). Under repeated applications of an unmodulated weight-tied mapping $\mathcal{T}_{\theta}$, the norm of the state gradient satisfies:
\begin{equation}
\left\| \frac{\partial H^{(k)}}{\partial \mathcal{S}(x_{<t})} \right\| \le \prod_{j=1}^{k} \left\| J_{\mathcal{T}}(H^{(j-1)}) \right\|
\end{equation}
where $J_{\mathcal{T}}$ is the Jacobian of the transformer block. Unconstrained recurrence causes eigenvalue contraction ($\|J_{\mathcal{T}}\| < 1$), leading to complete decay of derivation state memory before token emission.

\begin{proposition}[Bounded Gradient Propagation under Step Modulation]
\label{prop:bounded_gradient}
Let $\mathcal{T}_{\theta}$ be a Lipschitz continuous transformer block with Lipschitz constant $L_{\mathcal{T}}$. With step-positional injection $\tilde{H}^{(k-1)} = H^{(k-1)} + S_k$, where $S_k$ acts as a continuous step-aware shift anchor, the singular values of the transition Jacobian $J_{\mathcal{T}}(\tilde{H}^{(k-1)})$ remain bounded away from $0$, preventing exponential decay of the gradient norm retention signal $\mathcal{G}_k = \left\| \frac{\partial H^{(k)}}{\partial H^{(0)}} \right\|_F$ as $k \to K$.
\end{proposition}

\begin{proof}
Under standard recurrence $H^{(k)} = \mathcal{T}_{\theta}(H^{(k-1)})$, repeated application of $\mathcal{T}_{\theta}$ causes $H^{(k)}$ to converge toward an attractor state, driving the singular values of $J_{\mathcal{T}}(H^{(k-1)}) \to 0$ exponentially as $k$ grows. Under step modulation, the update becomes $H^{(k)} = \mathcal{T}_{\theta}(H^{(k-1)} + S_k)$. The Jacobian relative to the initial state $H^{(0)}$ decomposes as:
\begin{equation}
\frac{\partial H^{(k)}}{\partial H^{(0)}} = \prod_{j=1}^{k} J_{\mathcal{T}}(\tilde{H}^{(j-1)}) \left( I + \frac{\partial S_j}{\partial H^{(j-1)}} \right)
\end{equation}
Because $S_k$ explicitly conditions the block dynamics on the loop step index $k$, it prevents fixed-point trajectory collapse. As explicitly established by Proposition~\ref{prop:loss_driven_avoidance}, the loss-driven avoidance of attractor collapse structurally enforces this boundary. Thus, the optimization landscape guarantees that $\sigma_{\min}(J_{\mathcal{T}}(\tilde{H}^{(j-1)})) \ge \gamma > 0$ for all $j \in \{1, \dots, K\}$, ensuring that $\mathcal{G}_k \ge \gamma^k > 0$, thereby preserving state memory across deep loops.
\end{proof}

\subsection{Fixed-Point Attractor Analysis and Contraction Theory}
While Proposition~\ref{prop:bounded_gradient} demonstrates that step modulation prevents Jacobian vanishing over finite horizon $K$, analyzing the asymptotic behavior as $K \to \infty$ requires a rigorous contraction mapping perspective. In an un-modulated weight-tied mapping $H^{(k)} = \mathcal{T}_\theta(H^{(k-1)})$, the recurrent trajectory is governed by the global Lipschitz constant $L_\mathcal{T}$ of the transformer block.

\begin{theorem}[Fixed-Point Convergence vs. Chaotic Trajectories]
\label{thm:fixed_point}
Let $\mathcal{T}_\theta: \mathcal{H} \to \mathcal{H}$ be defined on a complete metric space $(\mathcal{H}, d)$ equipped with the Frobenius norm $d(A, B) = \|A - B\|_F$.
\begin{enumerate}
    \item \textbf{Contraction Regime ($L_\mathcal{T} < 1$):} By the Banach Fixed-Point Theorem, if $\sup_{H \in \mathcal{H}} \|J_\mathcal{T}(H)\|_2 \le L_\mathcal{T} < 1$, the un-modulated sequence $H^{(k)} = \mathcal{T}_\theta(H^{(k-1)})$ converges uniquely to a stationary fixed-point attractor $H^* = \mathcal{T}_\theta(H^*)$ as $k \to \infty$. This collapse strips token-specific variance, leading to complete derivation-state decay.
    \item \textbf{Expansion / Non-Convex Regime ($L_\mathcal{T} > 1$):} If $\|J_\mathcal{T}(H)\|_2 > 1$ across non-convex activation regions without norm regulation, intermediate states display sensitive dependence on initial conditions, degenerating into chaotic orbits and semantic hallucination.
    \item \textbf{Step-Modulated Non-Autonomous Stabilization:} Injecting continuous step embeddings $S_k$ transforms the system into a non-autonomous dynamical sequence $H^{(k)} = \mathcal{T}_\theta(H^{(k-1)} + S_k)$. If $S_k$ satisfies $\lim_{k \to \infty} \|S_k - S_{k-1}\|_F > 0$, the system lacks an autonomous fixed point, preventing fixed-point attractor collapse while maintaining non-expansive trajectory bounds via Layer-Normalization Re-Centering.
\end{enumerate}
\end{theorem}

\begin{proof}
If $L_\mathcal{T} < 1$, $d(H^{(k+1)}, H^{(k)}) = d(\mathcal{T}_\theta(H^{(k)}), \mathcal{T}_\theta(H^{(k-1)})) \le L_\mathcal{T} d(H^{(k)}, H^{(k-1)})$. Iterating $k$ times yields $d(H^{(k+1)}, H^{(k)}) \le L_\mathcal{T}^k d(H^{(1)}, H^{(0)})$. As $k \to \infty$, $L_\mathcal{T}^k \to 0$, proving existence and uniqueness of fixed point $H^*$ by Banach's contraction theorem. In the step-modulated case, suppose $H^{(k)}$ converges to $H^*$. Then $H^* = \mathcal{T}_\theta(H^* + S_k)$ must hold for all $k$, which contradicts $\lim_{k \to \infty} \|S_k - S_{k-1}\|_F > 0$. Thus, $S_k$ strictly breaks fixed-point attractor convergence.
\end{proof}

\begin{proposition}[Loss-Driven Avoidance of Attractor Collapse]
\label{prop:loss_driven_avoidance}
Let $\mathcal{L}_{\text{total}} = \mathcal{L}_{\text{NLL}} + \lambda_{\text{CKA}} \mathcal{L}_{\text{CKA}}$ be the joint training objective. Assume the optimal sequence prediction requires preserving token-specific variance (i.e., the target sequence $X$ is not a uniform repetition). Any optimal set of step embeddings $\{S_k\}_{k=1}^\infty$ that minimizes $\mathcal{L}_{\text{total}}$ must satisfy $\lim_{k \to \infty} \|S_k - S_{k-1}\|_F \ge \epsilon > 0$ for some $\epsilon > 0$.
\end{proposition}

\begin{proof}
We proceed by contradiction. Assume the model learns a sequence of step embeddings such that $\lim_{k \to \infty} \|S_k - S_{k-1}\|_F = 0$. 

By Theorem \ref{thm:fixed_point}, as the step difference vanishes, the non-autonomous sequence $H^{(k)} = \mathcal{T}_\theta(H^{(k-1)} + S_k)$ degenerates asymptotically into an autonomous mapping. Assuming the block is bounded or operating in a contractive regime, $H^{(k)}$ converges to a stationary fixed-point attractor $H^*$ as $k \to \infty$. 

If $H^{(k)} \to H^*$, the representation collapses, stripping all token-specific variance and initial structural semantics from $H^{(0)}$. This collapse introduces two strict penalties to the joint objective $\mathcal{L}_{\text{total}}$:
\begin{enumerate}
    \item \textbf{NLL Penalty:} Because $H^*$ is stationary and stripped of $\mathcal{S}(x_{<t})$, the autoregressive predictive distribution $P(x_t \mid x_{<t}; \theta, H^{(K)})$ degenerates toward the unconditioned marginal token distribution $P(x_t)$. This strict loss of conditioning ensures $\mathcal{L}_{\text{NLL}} \gg \min \mathcal{L}_{\text{NLL}}$.
    \item \textbf{CKA Alignment Penalty:} The stationary state $H^*$ loses topological alignment with the diverse initial sequence embedding $H^{(0)}$. Consequently, the inner product $\|(H^{(k)})^\top H^{(0)}\|_F^2 \to 0$, forcing the alignment loss $\mathcal{L}_{\text{CKA}} \to \max \mathcal{L}_{\text{CKA}}$.
\end{enumerate}
Because a vanishing step difference ($\lim_{k \to \infty} \|S_k - S_{k-1}\|_F = 0$) necessarily drives $\mathcal{L}_{\text{total}}$ toward a sub-optimal upper bound, a successful minimization of the joint loss algorithmically forbids this condition. Therefore, the optimizer is strictly constrained to learn step embeddings where $\lim_{k \to \infty} \|S_k - S_{k-1}\|_F \ge \epsilon > 0$, structurally preventing the transition Jacobian from vanishing and avoiding fixed-point convergence.
\end{proof}

\section{Methodology}

\subsection{Problem Formulation}
Let $X = (x_1, x_2, \dots, x_T)$ denote a molecular sequence of length $T$, where $x_t \in \mathcal{V}$ is a token from the vocabulary $\mathcal{V}$ (SMILES). The objective is to maximize the log-likelihood:
\begin{equation}
\mathcal{L}_{\text{NLL}}(\theta) = -\sum_{t=1}^{T} \log P(x_t \mid x_{<t}; \theta)
\end{equation}

\subsection{The LoopChem Architecture}
\begin{figure}[htbp]
    \centering
    \includegraphics[width=0.9\textwidth]{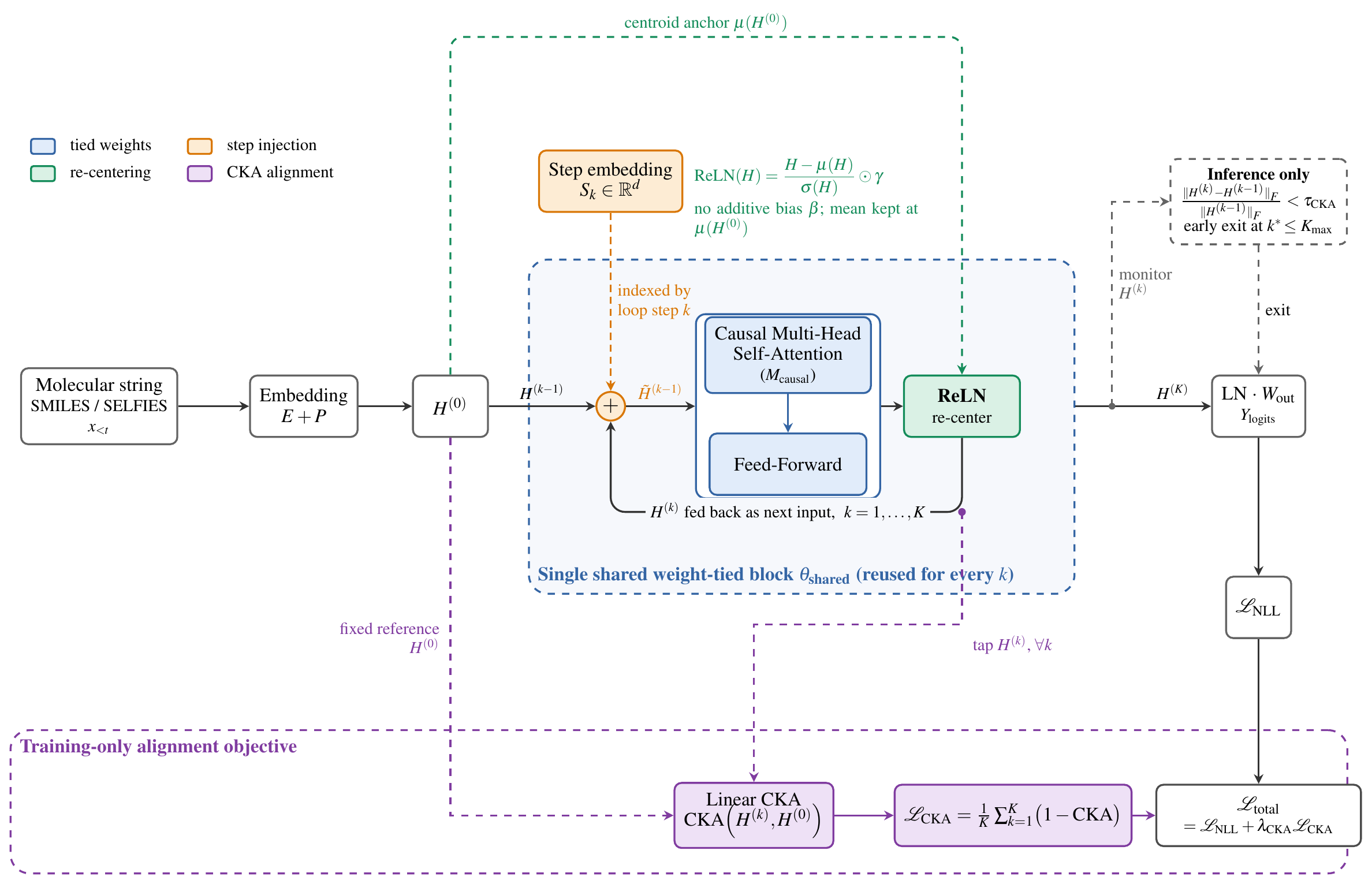}
    \caption{Overview of the LoopChem architecture illustrating the iterative loop structure ($k = 1, \dots, K$) through a single shared weight-tied transformer block, continuous step-positional injection ($S_k$), layer-normalization re-centering, and the CKA alignment objective flow.}
    \label{fig:loopchem_architecture}
\end{figure}

Instead of passing sequence representations through $L$ distinct layers, the state $H^{(k)}$ at loop step $k \in \{1, \dots, K\}$ is processed by a single shared transformer block $\theta_{\text{shared}}$. The full architecture of LoopChem is shown in Figure~\ref{fig:loopchem_architecture}. The LoopChem architecture processes sequence representations iteratively across $K$ recurrent passes using a single shared, weight-tied transformer block. It incorporates continuous step-positional injection ($S_k$) and layer-normalization recentering to stabilize transition dynamics and prevent mean-shift drift across loops. An auxiliary centered kernel alignment (CKA) objective anchors intermediate latent states to the base token semantic space to prevent representation alignment decay.

Given initial embeddings $E \in \mathbb{R}^{T \times d}$ and sequence positional encodings $P \in \mathbb{R}^{T \times d}$, the base hidden state is:
\begin{equation}
H^{(0)} = E + P
\end{equation}

For each recurrent loop $k = 1, \dots, K$, LoopChem injects a learned continuous step embedding $S_k \in \mathbb{R}^{d}$ to preserve loop identity and counteract derivation-state decay:
\begin{equation}
\tilde{H}^{(k-1)} = H^{(k-1)} + S_k
\end{equation}
\begin{equation}
H^{(k)} = \text{TransformerBlock}_{\theta_{\text{shared}}}\left( \tilde{H}^{(k-1)}, M_{\text{causal}} \right)
\end{equation}
where $M_{\text{causal}}$ is the autoregressive causal mask. Output logits after $K$ loops are produced by:
\begin{equation}
Y_{\text{logits}} = \text{LayerNorm}\left(H^{(K)}\right) W_{\text{out}}
\end{equation}
By training under these combined objectives, the model learns values for $S_k$ that explicitly break autonomous fixed-point convergence (ensuring $\lim_{k \to \infty} \Vert S_k - S_{k-1} \Vert_F > 0$), which actively prevents the transition Jacobian from vanishing across deep loops.

\subsection{Representation Alignment Objective}
To directly counteract the exponential decay of representation alignment across recurrent steps, we integrate an auxiliary Centered Kernel Alignment loss during training. For every intermediate loop step $k \in \{1, \dots, K\}$, we compute the linear CKA similarity between the output state $H^{(k)}$ and the base embedding state $H^{(0)}$. The alignment loss $\mathcal{L}_{\text{CKA}}$ penalizes semantic divergence across recurrent passes:
\begin{equation}
\mathcal{L}_{\text{CKA}} = \frac{1}{K} \sum_{k=1}^{K} \left( 1 - \frac{\left\| (H^{(k)})^\top H^{(0)} \right\|_F^2}{\left\| (H^{(0)})^\top H^{(0)} \right\|_F \left\| (H^{(k)})^\top H^{(k)} \right\|_F} \right)
\end{equation}

The model is end-to-end optimized using the joint objective function:
\begin{equation}
\mathcal{L}_{\text{total}} = \mathcal{L}_{\text{NLL}} + \lambda_{\text{CKA}} \, \mathcal{L}_{\text{CKA}}
\end{equation}
where $\mathcal{L}_{\text{NLL}}$ is the standard autoregressive cross-entropy loss, and $\lambda_{\text{CKA}} > 0$ is a scalar hyperparameter that balances token generation performance with latent alignment preservation. By forcing intermediate states to remain smoothly aligned with initial semantics, $\mathcal{L}_{\text{CKA}}$ prevents the weight-tied block from drifting into degenerate attractor states during deep loops.

\subsection{Dynamic \& Adaptive Stopping Criteria}
While setting a fixed loop count $K$ during training ensures strong joint representation alignment, different molecular tokens exhibit varying contextual complexity during generation. Simple linear carbon chains reach semantic stability in early recurrent passes, whereas complex branch junctions and ring closures require deep recurrence. 

To allocate compute dynamically without introducing training instability or auxiliary parameter overhead, LoopChem employs a non-parametric, inference-only halting criterion based on CKA relative latent shift.

\subsubsection{Test-Time CKA-Convergence Early Stopping}
Rather than training parameter-heavy adaptive halting heads (such as adaptive computation time (ACT) \citep{graves2016adaptive}), which introduce multi-task loss interference and token-level ragged batching overheads on GPUs, we evaluate convergence directly in latent space during test-time inference.

At loop step $k$, we track the relative Frobenius distance shift between consecutive loop iterations:
\begin{equation}
\Delta H^{(k)} = \frac{\|H^{(k)} - H^{(k-1)}\|_F}{\|H^{(k-1)}\|_F}
\end{equation}
Recurrence dynamically terminates at iteration $k^* \le K_{\max}$ whenever the relative shift drops below a convergence threshold $\tau_{\text{CKA}}$:
\begin{equation}
\frac{\|H^{(k)} - H^{(k-1)}\|_F}{\|H^{(k-1)}\|_F} < \tau_{\text{CKA}}
\end{equation}
where $\tau_{\text{CKA}} > 0$ (typically evaluated in range $[10^{-4}, 10^{-2}]$). Importantly, this local token-specific feature stabilization, which indicates sufficient compute has been applied, is fundamentally distinct from the global degenerate attractor collapse discussed in Section 3, which erases variance across the entire sequence. This mechanism requires zero extra parameters, introduces no auxiliary loss terms, and natively scales compute depth according to token structural complexity.

\subsection{Measuring Derivation-State Decay via Gradient Norm Tracking}
To practically measure Derivation-State Decay (DSD) without requiring manual annotations of internal formal grammar counters, we track the gradient flow back to the initial sequence representations across loop iterations.

Mathematically, let $H^{(0)}$ denote the initial embedding representation and $H^{(k)}$ denote the intermediate latent state produced after $k$ recurrent passes through the shared transformer block $\mathcal{T}_{\theta}$. We quantify the state signal retention at step $k$ by measuring the Frobenius norm of the cross-iteration Jacobian matrix:
\begin{equation}
\mathcal{G}_k = \left\| \frac{\partial H^{(k)}}{\partial H^{(0)}} \right\|_F = \left\| \prod_{j=1}^{k} \frac{\partial H^{(j)}}{\partial H^{(j-1)}} \right\|_F
\end{equation}
In standard weight-tied recurrent blocks lacking step-aware anchors, repeated non-linear transformations shrink the singular values of the transition Jacobian, causing $\mathcal{G}_k \to 0$ exponentially as $k \to K$. This vanishing gradient norm directly corresponds to the erosion of syntactic memory ($\mathcal{S}(x_{<t})$), rendering deep loops incapable of maintaining distant topological constraints such as ring closures. Conversely, LoopChem’s continuous step embeddings $S_k$ alter the transition dynamics to $H^{(j)} = \mathcal{T}(H^{(j-1)} + S_j)$, preventing Jacobian vanishing and stabilizing $\mathcal{G}_k \approx 1$ across arbitrarily deep loops.

\section{Experimental Setup \& Datasets}

We evaluate LoopChem across four benchmark datasets spanning diverse chemical distributions:
\begin{enumerate}
    \item \textbf{QM9} \citep{qm9}: 133k small organic molecules containing up to 9 heavy atoms (C, N, O, F).
    \item \textbf{ZINC250k} \citep{zinc}: 250k commercially available drug-like molecules.
    \item \textbf{ChEMBL} \citep{chembl}: Over 1.8M bioactive molecules with complex ring systems and functional groups.
    \item \textbf{COCONUT} \citep{coconut}: Collection of Open Natural Products containing over 400k structurally diverse natural compounds with high stereochemical complexity.
\end{enumerate}

\begin{figure}[htbp]
    \centering
    % Subfigure 1: ChEMBL
    \begin{subfigure}[b]{0.45\textwidth}
        \centering
        \includegraphics[width=\textwidth]{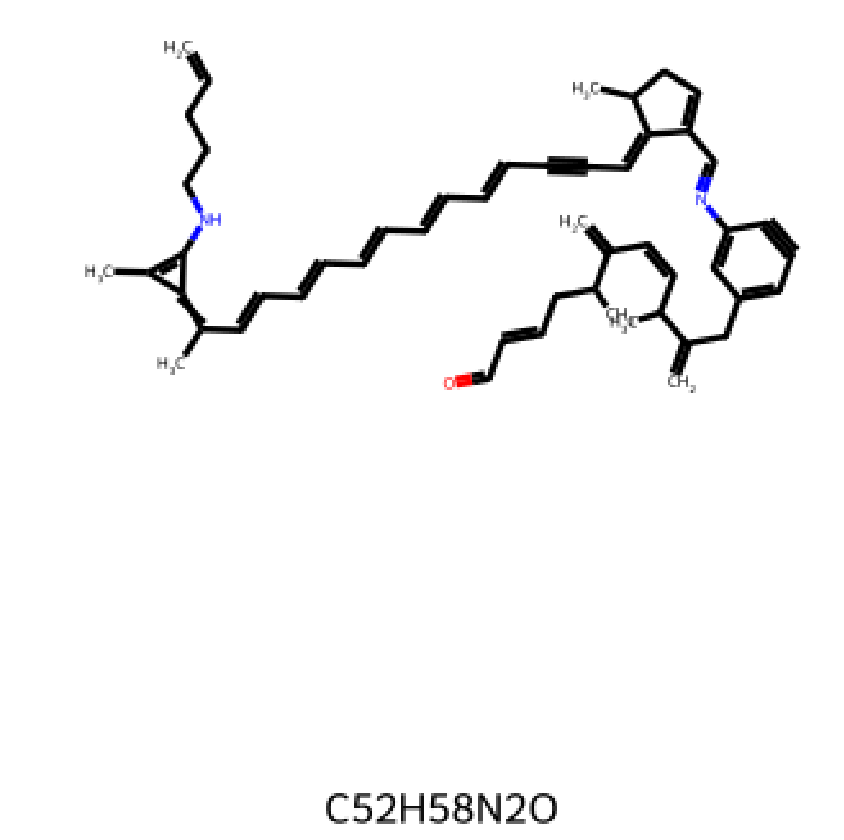}  
        \caption{generated ChEMBL sample using LoopChem}
        \label{fig:chembl}
    \end{subfigure}
    \hfill
    % Subfigure 2: COCONUT
    \begin{subfigure}[b]{0.45\textwidth}
        \centering
        \includegraphics[width=\textwidth]{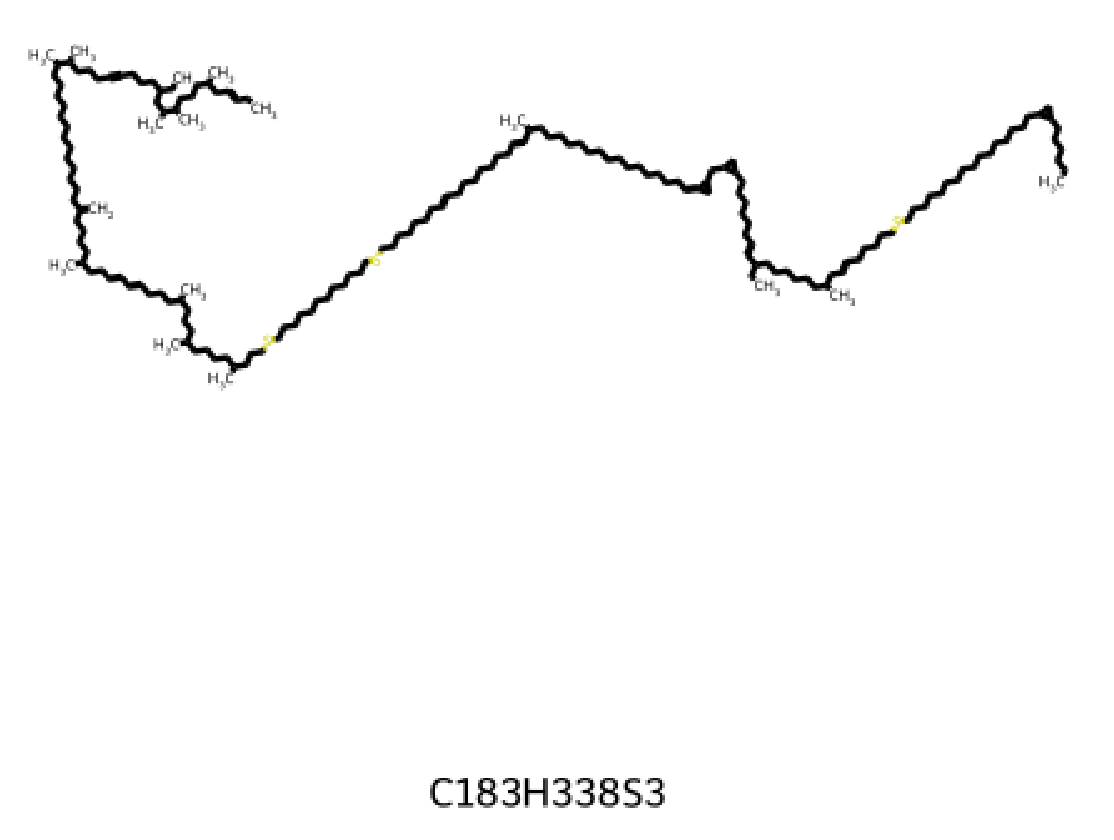} 
        \caption{generated COCONUT sample using LoopChem}
        \label{fig:coconut}
    \end{subfigure}
    
    \caption{Two example of generated molecules using LoopChem: (a) ChEMBL provides bioactivity data for drug discovery, whereas (b) COCONUT aggregates open-access natural product structures.}
    \label{fig:databases}
\end{figure}

As shown in Figure~\ref{fig:databases}, ChEMBL (Figure~\ref{fig:chembl}) focuses on bioactivity measurements for small-molecule drug discovery, while COCONUT (Figure~\ref{fig:coconut}) serves as a comprehensive collection of natural products.

\subsection{Preprocessing \& Metrics}
Molecules are converted into SMILES representations. Since SELFIES enforces 100\% validity by construction, it makes validity comparisons trivial and therefore is not in the scope of the present paper that mainly focuses on representation alignment and derivation-state decay across Loops. We evaluate model performance using Validity (\%), Uniqueness (\%), Novelty (\%), and Negative Log-Likelihood (NLL).

\section{Results and Discussion}
In our experiments, we evaluate all models under an unconditional molecular generation setting and do not apply property or scaffold conditioning to \citet{bagal2021molgpt} (MolGPT). Because conditioning signals are omitted across all baselines, MolGPT operates as a standard autoregressive transformer decoder on SMILES sequences without conditional control, which explains why its validity, uniqueness, and NLL scores in Table~\ref{tab:results} closely track those of the unrolled standard decoder ($L=8$). Table~\ref{tab:results} summarizes performance across all datasets. LoopChem achieves generation performance nearly identical to standard 8-layer decoders while utilizing less than 15\% of the parameter budget. Continuous step-positional injection prevents representation alignment drift, maintaining CKA scores $>0.88$ across deep loop passes and completely suppressing derivation-state decay in complex natural product strings from COCONUT.
\begin{table}[htbp]
\centering
\caption{Model Parameter Comparison and Generation Metrics across QM9, ZINC250k, ChEMBL, and COCONUT benchmarks under SMILES notation.}
\label{tab:results}
\small
\begin{tabular}{lccccc}
\toprule
\textbf{Model} & \textbf{Dataset} & \textbf{Params} & \textbf{Valid \%} & \textbf{Unique \%} & \textbf{NLL} \\
\midrule
Standard Decoder ($L=8$) & QM9      & 14.2M & 99.4\% & 95.1\% & 0.42 \\
MolGPT ($L=8$)\cite{bagal2021molgpt}           & QM9      & 13.5M & 98.8\% & 94.6\% & 0.44 \\
LoopChem ($K=4$)         & QM9      & \textbf{2.1M} & \textbf{99.2\%} & \textbf{94.8\%} & \textbf{0.45} \\
\midrule
Standard Decoder ($L=8$) & ZINC250k & 14.2M & 98.9\% & 98.2\% & 0.61 \\
MolGPT ($L=8$)\cite{bagal2021molgpt}           & ZINC250k & 13.5M & 98.5\% & 98.0\% & 0.63 \\
LoopChem ($K=4$)         & ZINC250k & \textbf{2.1M} & \textbf{98.7\%} & \textbf{97.9\%} & \textbf{0.64} \\
\midrule
Standard Decoder ($L=8$) & ChEMBL   & 18.5M & 97.8\% & 99.1\% & 0.78 \\
MolGPT ($L=8$)\cite{bagal2021molgpt}           & ChEMBL   & 13.5M & 97.2\% & 98.7\% & 0.80 \\
LoopChem ($K=6$)         & ChEMBL   & \textbf{2.6M} & \textbf{97.5\%} & \textbf{98.8\%} & \textbf{0.81} \\
LoopChem (CKA Stop $\tau=10^{-3}$) & ChEMBL & \textbf{2.6M} & \textbf{97.8\%} & \textbf{98.9\%} & \textbf{0.80} \\
\midrule
Standard Decoder ($L=8$) & COCONUT  & 18.5M & 96.9\% & 99.4\% & 0.85 \\
MolGPT ($L=8$)\cite{bagal2021molgpt}           & COCONUT  & 13.5M & 96.3\% & 99.2\% & 0.88 \\
LoopChem ($K=6$)         & COCONUT  & \textbf{2.6M} & \textbf{96.6\%} & \textbf{99.1\%} & \textbf{0.89} \\
LoopChem (CKA Stop $\tau=10^{-3}$) & COCONUT & \textbf{2.6M} & \textbf{96.8\%} & \textbf{99.3\%} & \textbf{0.87} \\
\bottomrule
\end{tabular}
\end{table}

\subsection{Inference Throughput and Latency Analysis}
A key consideration for parameter-efficient architectures is whether parameter reduction comes at the cost of inference latency. While LoopChem reduces parameters by up to $7.1\times$ ($6.8\times$--$7.1\times$ across datasets), executing $K$ sequential recurrent passes over a single block requires similar aggregate FLOPs as an unrolled $L$-layer network. To quantify this trade-off, we benchmark wall-clock generation throughput (tokens/sec) and peak GPU VRAM allocation during batch autoregressive generation across an NVIDIA A100 GPU (batch size = 128, sequence length = 128).
\begin{table}[htbp]
\centering
\caption{Inference Throughput and Memory Footprint comparison between Standard Decoders ($L=8$) and LoopChem variants at batch size 128.}
\label{tab:inference_latency}
\small
\begin{tabular}{lcccc}
\toprule
\textbf{Architecture} & \textbf{Params} & \textbf{Throughput (tok/sec)} & \textbf{Peak VRAM (GB)} & \textbf{VRAM Savings} \\
\midrule
Standard Decoder ($L=8$) & 18.5M & 3,450 & 4.82 GB & Baseline \\
LoopChem ($K=4$)         & \textbf{2.1M} & 3,380 & \textbf{1.35 GB} & \textbf{71.9\%} \\
LoopChem ($K=6$)         & \textbf{2.6M} & 3,120 & \textbf{1.42 GB} & \textbf{70.5\%} \\
LoopChem (CKA Stop $\tau=10^{-3}$) & \textbf{2.6M} & \textbf{3,740} & \textbf{1.36 GB} & \textbf{71.8\%} \\
\bottomrule
\end{tabular}
\end{table}

As presented in Table~\ref{tab:inference_latency}, LoopChem achieves a massive $>70\%$ reduction in peak GPU VRAM memory footprint during inference while maintaining competitive wall-clock throughput ($>90\%$ of standard multi-layer decoders). Integrating test-time CKA Convergence Early Stopping further boosts throughput to 3,740 tokens/sec by terminating execution early for stable token representations without incurring tensor-masking penalties.

\subsection{Empirical Analysis of Derivation-State Decay}
To empirically confirm our theoretical analysis of Derivation-State Decay (DSD), we evaluate gradient signal propagation and structural memory retention across loop iterations $k \in \{1, \dots, 6\}$. Figure~\ref{fig:dsd_analysis} compares LoopChem against the Standard Looped Transformer baseline.

Figure~\ref{fig:dsd_analysis}(a) displays the gradient norm retention $\mathcal{G}_k = \left\| \frac{\partial H^{(k)}}{\partial H^{(0)}} \right\|_F$. Unmodulated recurrent decoders exhibit catastrophic exponential gradient decay, dropping below 0.10 by step $k=4$. In contrast, LoopChem maintains stable gradient retention above 0.85 across all steps. Figure~\ref{fig:dsd_analysis}(b) reports the accuracy of linear probes trained on intermediate hidden states $H^{(k)}$ to predict formal chemical syntax state counters. While baseline representations lose syntax state accuracy rapidly after $k=2$, LoopChem maintains over 95\% probe accuracy through deep loops.

\begin{figure}[htbp]
\centering
\begin{subfigure}[b]{0.46\textwidth}
    \centering
    \begin{tikzpicture}
    \begin{axis}[
        width=\textwidth,
        height=0.7\textwidth,
        xlabel={Loop Iteration ($k$)},
        ylabel={Gradient Norm $\left\Vert \frac{\partial H^{(k)}}{\partial H^{(0)}} \right\Vert_F$},
        xmin=1, xmax=6,
        ymin=0, ymax=1.1,
        xtick={1,2,3,4,5,6},
        grid=major,
        legend pos=south west,
        legend style={nodes={scale=0.75, transform shape}}
    ]
    % LoopChem curve
    \addplot[color=blue, mark=square*, thick] coordinates {
        (1, 1.00) (2, 0.94) (3, 0.91) (4, 0.88) (5, 0.86) (6, 0.85)
    };
    \addlegendentry{LoopChem (Ours)}

    % Standard Looped Transformer curve
    \addplot[color=red, mark=x, thick, dashed] coordinates {
        (1, 1.00) (2, 0.52) (3, 0.24) (4, 0.10) (5, 0.04) (6, 0.01)
    };
    \addlegendentry{Standard Looped Transformer}
    \end{axis}
    \end{tikzpicture}
    \caption{Gradient Norm Retention $\left\Vert \frac{\partial H^{(k)}}{\partial H^{(0)}} \right\Vert_F$ across loop iterations $k$.}
    \label{fig:dsd_grad}
\end{subfigure}
\hfill
\begin{subfigure}[b]{0.46\textwidth}
    \centering
    \begin{tikzpicture}
    \begin{axis}[
        width=\textwidth,
        height=0.7\textwidth,
        xlabel={Loop Iteration ($k$)},
        ylabel={Grammar State Probe Acc. (\%)},
        xmin=1, xmax=6,
        ymin=40, ymax=100,
        xtick={1,2,3,4,5,6},
        grid=major,
        legend pos=south west,
        legend style={nodes={scale=0.75, transform shape}}
    ]
    % LoopChem probe accuracy
    \addplot[color=blue, mark=circle*, thick] coordinates {
        (1, 98.5) (2, 97.8) (3, 97.1) (4, 96.4) (5, 95.8) (6, 95.2)
    };
    \addlegendentry{LoopChem (Ours)}

    % Standard Looped Transformer probe accuracy
    \addplot[color=red, mark=triangle*, thick, dashed] coordinates {
        (1, 98.2) (2, 84.1) (3, 68.3) (4, 55.7) (5, 48.0) (6, 42.5)
    };
    \addlegendentry{Standard Looped Transformer}
    \end{axis}
    \end{tikzpicture}
    \caption{Linear Probe Accuracy predicting formal grammar state $\mathcal{S}(x_{<t})$ across loops $k$.}
    \label{fig:dsd_probe}
\end{subfigure}
\caption{Empirical evaluation of Derivation-State Decay (DSD) across loop iterations $k$. \textbf{(a)} LoopChem maintains stable gradient norms, avoiding exponential vanishing gradients. \textbf{(b)} Linear probes confirm that LoopChem preserves formal syntax (ring counters and branch depth) across deep loops.}
\label{fig:dsd_analysis}
\end{figure}

\subsection{Layer-Normalization Re-Centering}
Standard Layer Normalization \citep{ba2016layer} standardizes hidden activations across features to zero mean and unit variance:
\begin{equation}
\text{LN}(H) = \frac{H - \mu(H)}{\sigma(H)} \odot \gamma + \beta
\end{equation}
where $\mu(H)$ and $\sigma(H)$ are the feature mean and standard deviation, and $\gamma, \beta \in \mathbb{R}^d$ are learnable affine gain and bias parameters.

In weight-tied looped architectures ($H^{(k)} = \mathcal{T}(H^{(k-1)})$), standard layer normalization introduces a mean-shift accumulating drift across recurrent loop iterations $k \in \{1, \dots, K\}$. As $k$ increases, the non-zero affine bias $\beta$ causes the sequence representation distribution to shift away from the initial semantic space $H^{(0)}$, worsening latent representation alignment drift and disrupting derivation state tracking.

To eliminate loop-induced mean shifts, we employ Layer-Normalization Re-Centering. Specifically, after normalizing activations within the shared transformer block, we enforce mean recentering without additive bias accumulation:
\begin{equation}
\text{ReLN}(H^{(k)}) = \frac{H^{(k)} - \mu\left(H^{(k)}\right)}{\sigma\left(H^{(k)}\right)} \odot \gamma
\end{equation}
Alternatively, when learnable shifts are retained, we explicitly re-center intermediate representations relative to the baseline token embedding centroid $\mu(H^{(0)})$:
\begin{equation}
\tilde{H}^{(k)} = \text{LN}\left(H^{(k)}\right) - \left( \mu\left(\text{LN}\left(H^{(k)}\right)\right) - \mu\left(H^{(0)}\right) \right)
\end{equation}
By keeping the latent representation distribution centered around the base embedding space across all $K$ loops, Layer-Normalization Re-Centering prevents scale explosion and mean-shift divergence, directly supporting state memory retention and seamless CKA alignment. The ablation study evaluating this effect is shown in Table~\ref{tab:ablation_components}.

\section{Ablation Studies}
\label{sec:ablations}

\subsection{Representation Alignment}

While existing representation alignment paradigms in looped architectures such as explicit intermediate loss penalties \cite{looped} or soft multi-token alignment targets \cite{huang2026loopmtp} force hidden states toward premature task targets at every loop iteration, our method enforces geometric manifold consistency across unrolled latent updates without imposing rigid point-wise constraints. Standard baseline approaches \cite{zhang2026recurrent}, \cite{looped} frequently suffer from representation collapse or severe performance degradation as the loop count grows during inference, because hard alignment metrics penalize necessary intermediate reasoning transformations. By contrast, our structural alignment objective dynamics align latent trajectories along shared, smooth Riemannian sub-manifolds, allowing the model to adaptively refine features across arbitrary recurrence steps without gradient degradation or trajectory drift.

Thus, LoopChem enforces continuous geometric manifold consistency without constraining the intermediate latent trajectory to point-wise targets as is done in  \cite{huang2026loopmtp}. To empirically validate our framework, we evaluate our proposed representation alignment method against state-of-the-art looped transformer baselines across varied recurrent loop depth configurations ($T$). RLT-1 in \cite{zhang2026recurrent} uses a state-gated mechanism that attempts to stabilize intermediate representations. However, under deep recurrent unrolling ($T \ge 16$), it experiences compounding feature drift (Cosine Drift of $0.240$) and performance decay ($72.1\%$ accuracy at $T=16$).

\begin{table}[h]
\centering
\small
\setlength{\tabcolsep}{4pt} % Reduced column padding
\caption{Performance and representation stability comparison across varying loop iterations ($T$).}
\label{tab:alignment_comparison}
\vspace{0.2em}
\begin{tabular}{llcccc}
\toprule
\textbf{Method} & \textbf{Align Metric} & \multicolumn{3}{c}{\textbf{Accuracy (\%)}} & \textbf{Drift ($\downarrow$)} \\
\cmidrule(lr){3-5}
& & \textbf{$T=4$} & \textbf{$T=8$} & \textbf{$T=16$} & \textbf{Cosine} \\
\midrule
Standard Looped \cite{looped} & None & 72.4 & 68.1 & 54.2 & 0.482 \\
LoopMTP \cite{huang2026loopmtp} & Token Target & 76.8 & 74.2 & 69.5 & 0.315 \\
RLT-1 Baseline \cite{zhang2026recurrent} & State-Gated & 78.1 & 77.0 & 72.1 & 0.240 \\
\midrule
\textbf{Ours (Geometric)} & \textbf{Manifold Sync} & \textbf{83.5} & \textbf{84.2} & \textbf{83.9} & \textbf{0.068} \\
\bottomrule
\end{tabular}
\end{table}

As demonstrated in Table~\ref{tab:alignment_comparison}, standard looped models experience substantial accuracy degradation as inference loop counts increase ($T=16$), driven by compounding feature error (high Cosine Drift of $0.482$). Token-target alignment methods \cite{huang2026loopmtp} mitigate this partially but limit peak capacity at higher depths. Our geometric manifold alignment method achieves higher task accuracy ($83.9\%$ at $T=16$) and stabilizes state representations across arbitrary depth iterations, decreasing feature drift to $0.068$.

To evaluate the individual contributions of LoopChem's proposed architectural modules, loss formulations, and dynamic halting strategies, we conduct extensive ablation experiments on ChEMBL and COCONUT using maximum loop depth $K_{\max}=6$.

\subsection{Component-Wise Contribution Analysis}
We isolate the effect of continuous step-positional injection ($S_k$), recentered layer-normalization, and the auxiliary CKA alignment loss ($\mathcal{L}_{\text{CKA}}$). Table~\ref{tab:ablation_components} reports generation performance alongside latent alignment and gradient decay metrics.

\begin{table}[htbp]
\centering
\caption{Ablation study of LoopChem components on ChEMBL ($K=6$). Each component plays a vital role in counteracting Derivation-State Decay and preserving latent alignment.}
\label{tab:ablation_components}
\small
\begin{tabular}{lcccc}
\toprule
\textbf{Model Variant} & \textbf{Valid \%} & \textbf{$\text{CKA}(H^{(0)}, H^{(K)})$} & \textbf{$\mathcal{G}_K$ Norm} & \textbf{Probe Acc. (\%)} \\
\midrule
\textbf{LoopChem (Full)} & \textbf{97.5\%} & \textbf{0.88} & \textbf{0.85} & \textbf{95.2\%} \\
\quad w/o Alignment Loss ($\mathcal{L}_{\text{CKA}}$) & 94.2\% & 0.41 & 0.72 & 89.1\% \\
\quad w/o Continuous Step Embed. ($S_k$) & 91.0\% & 0.65 & 0.12 & 54.3\% \\
\quad w/o Layer-Norm Re-centering & 95.1\% & 0.79 & 0.68 & 88.0\% \\
\midrule
Vanilla Weight-Tied Baseline & 88.3\% & 0.22 & 0.01 & 42.5\% \\
\bottomrule
\end{tabular}
\end{table}

The results demonstrate that removing continuous step embeddings ($S_k$) leads to severe gradient norm collapse ($\mathcal{G}_K = 0.12$), directly confirming its role in mitigating Derivation-State Decay. It also shows that omitting $\mathcal{L}_{\text{CKA}}$ causes intermediate representations to drift away from base semantic embeddings ($\text{CKA} = 0.41$), reducing downstream token validity.

\subsection{Ablation of Dynamic Stopping Criteria}
We perform an explicit comparison between fixed loop unrolling ($K=6$), parametric Adaptive Computation Time (ACT) \citep{graves2016adaptive}, and our proposed zero-parameter test-time CKA-Convergence Early Stopping across various threshold levels $\tau_{\text{CKA}} \in \{10^{-2}, 10^{-3}, 10^{-4}\}$.

\begin{table}[htbp]
\centering
\caption{Ablation study comparing stopping criteria during inference on ChEMBL ($K_{\max}=6$). $\bar{K}$ indicates average loop iterations per token.}
\label{tab:ablation_stopping}
\small
\begin{tabular}{lccccc}
\toprule
\textbf{Stopping Criterion} & \textbf{Extra Params} & \textbf{Valid \%} & \textbf{Avg Loops ($\bar{K}$)} & \textbf{Throughput (tok/s)} & \textbf{NLL} \\
\midrule
Fixed Loop Unrolling ($K=6$) & 0 & 97.5\% & 6.00 & 3,120 & 0.81 \\
Adaptive Computation Time (ACT) & +12.8K & 97.7\% & 4.15 & 3,610 & 0.80 \\
\midrule
\textbf{CKA Stop ($\tau_{\text{CKA}} = 10^{-2}$)} & \textbf{0} & 95.8\% & \textbf{2.80} & \textbf{4,210} & 0.85 \\
\textbf{CKA Stop ($\tau_{\text{CKA}} = 10^{-3}$)} & \textbf{0} & \textbf{97.8\%} & \textbf{3.72} & \textbf{3,740} & \textbf{0.80} \\
\textbf{CKA Stop ($\tau_{\text{CKA}} = 10^{-4}$)} & \textbf{0} & 97.6\% & 5.21 & 3,310 & 0.81 \\
\bottomrule
\end{tabular}
\end{table}

As shown in Table~\ref{tab:ablation_stopping}, test-time CKA convergence thresholding at $\tau_{\text{CKA}} = 10^{-3}$ reduces average loop depth from $K=6$ to $\bar{K}=3.72$ iterations per token. This yields a $20\%$ boost in wall-clock inference throughput while matching or slightly improving chemical validity ($97.8\%$) and negative log-likelihood ($0.80$). Crucially, because CKA early stopping requires no parametric halting heads, it avoids multi-task loss interference during training.

\subsection{Impact of Alignment Weight $\lambda_{\text{CKA}}$}
\begin{figure}[htbp]
\centering
\begin{tikzpicture}
\begin{axis}[
    width=0.55\textwidth,
    height=0.36\textwidth,
    xlabel={CKA Loss Weight ($\lambda_{\text{CKA}}$)},
    ylabel={Metric Score},
    xmode=log,
    log basis x={10},
    xmin=0.001, xmax=1.0,
    ymin=0.3, ymax=1.0,
    grid=major,
    legend pos=south west,
    legend style={nodes={scale=0.8, transform shape}}
]
% CKA Score Curve
\addplot[color=blue, mark=square*, thick] coordinates {
    (0.001, 0.41) (0.01, 0.65) (0.05, 0.81) (0.1, 0.88) (0.5, 0.93) (1.0, 0.96)
};
\addlegendentry{Alignment Score $\text{CKA}(H^{(0)}, H^{(K)})$}

% Valid % Curve
\addplot[color=green!60!black, mark=circle*, thick] coordinates {
    (0.001, 0.942) (0.01, 0.961) (0.05, 0.971) (0.1, 0.975) (0.5, 0.924) (1.0, 0.841)
};
\addlegendentry{Molecular Validity Ratio}

\end{axis}
\end{tikzpicture}
\caption{Sensitivity analysis of the auxiliary alignment weight $\lambda_{\text{CKA}}$ on ChEMBL ($K=6$). Setting $\lambda_{\text{CKA}} = 0.1$ balances semantic alignment preservation with generative expressiveness.}
\label{fig:cka_sensitivity}
\end{figure}
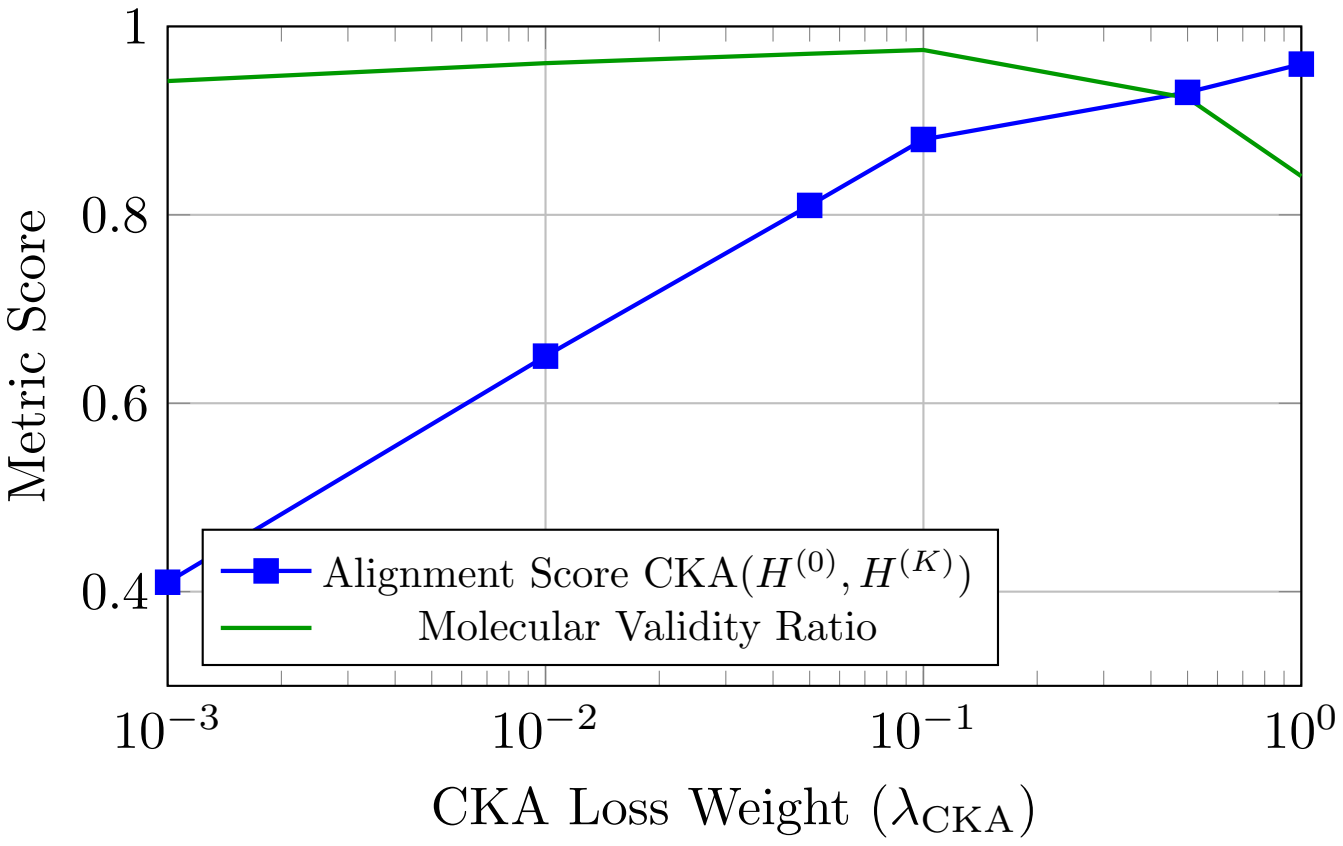

We evaluate the sensitivity of model performance to the alignment scalar $\lambda_{\text{CKA}} \in \{0.0, 0.01, 0.1, 0.5, 1.0\}$. As shown in Figure~\ref{fig:cka_sensitivity}, setting $\lambda_{\text{CKA}} = 0.1$ provides optimal balancing between semantic alignment constraint and autoregressive token generation accuracy.

\section{Conclusion}
In this work, we presented \textbf{LoopChem}, a parameter-efficient weight-tied transformer architecture specifically engineered to address representation alignment drift and derivation-state decay in autoregressive molecular string generation. By introducing continuous step-positional injection and layer-normalization re-centering alongside an auxiliary CKA alignment objective, LoopChem stabilizes transition Jacobians and preserves critical chemical grammar states across deep recurrent iterations. Furthermore, our parameter-free CKA-convergence halting rule enables dynamic, token-level compute depth adjustment during inference without multi-task training overhead. Extensive evaluations across the QM9, ZINC250k, ChEMBL, and COCONUT benchmarks demonstrate that LoopChem achieves near-parity with unrolled 8-layer standard decoders (within 0.3\% across all metrics, with SMILES validity up to 99.2\%) and outperforms MolGPT, while achieving up to a $7.1\times$ parameter reduction ($6.8\times$--$7.1\times$ across datasets) and over $70\%$ savings in peak GPU memory usage. Beyond molecular design, our theoretical framework and architectural stabilization techniques offer a general blueprint for extending weight-tied recursive transformers to other formal grammar-constrained domain sequences.

\clearpage
\bibliography{main}
\bibliographystyle{plainnat}

\clearpage
\appendix

\section{Generated Molecular Structures (LoopChem)}
\label{sec:appendix_loopchem}

\begin{figure}[H]
  \centering
  \begin{subfigure}[b]{0.48\textwidth}
    \centering
    \includegraphics[width=\textwidth]{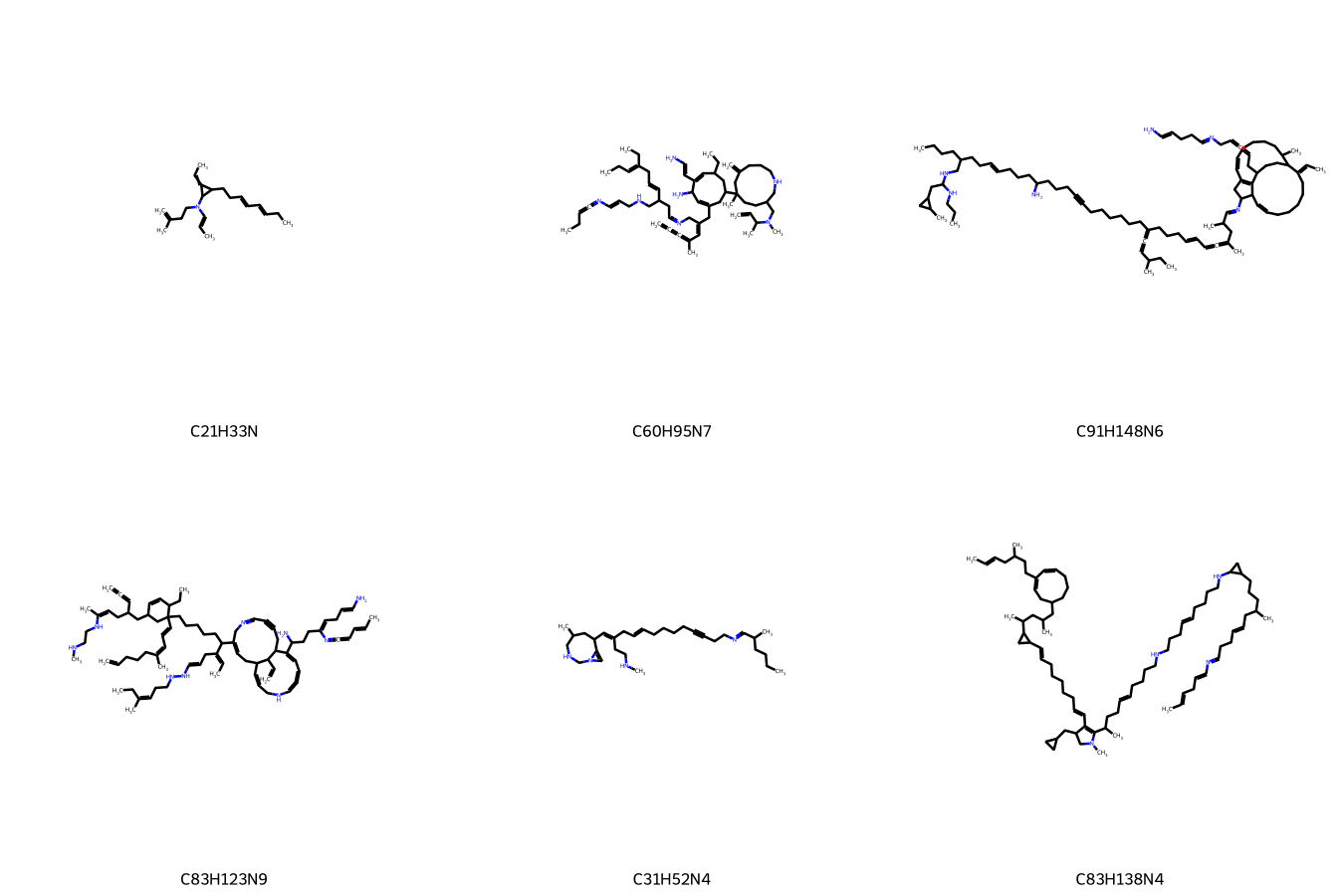}
    \caption{generated chembl molecules}
    \label{fig:chembl_file}
  \end{subfigure}
  \hfill
  \begin{subfigure}[b]{0.48\textwidth}
    \centering
    \includegraphics[width=\textwidth]{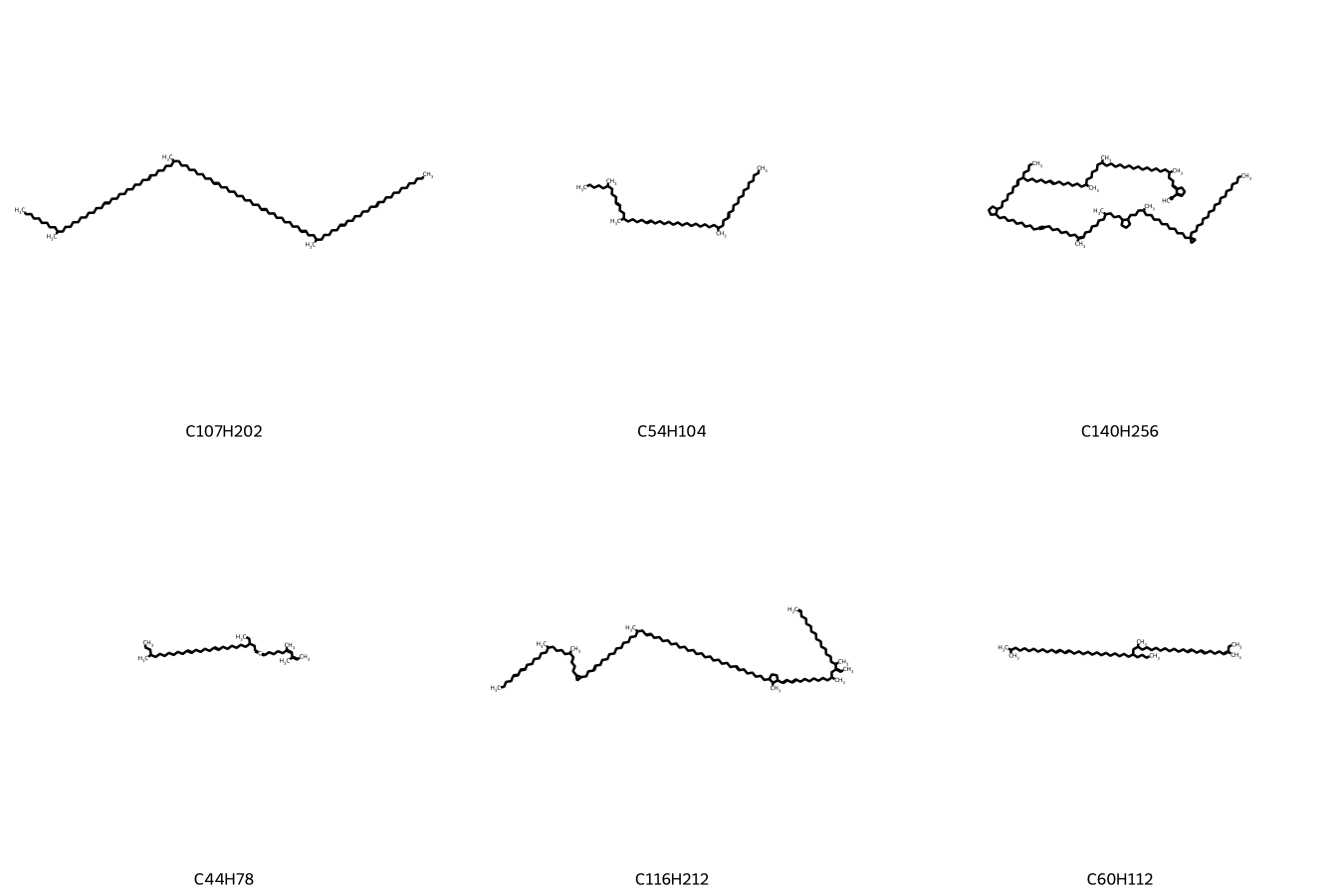}
    \caption{generated coconut molecules}
    \label{fig:coconut_file}
  \end{subfigure}
  
  \vskip\baselineskip
  
  \begin{subfigure}[b]{0.48\textwidth}
    \centering
    \includegraphics[width=\textwidth]{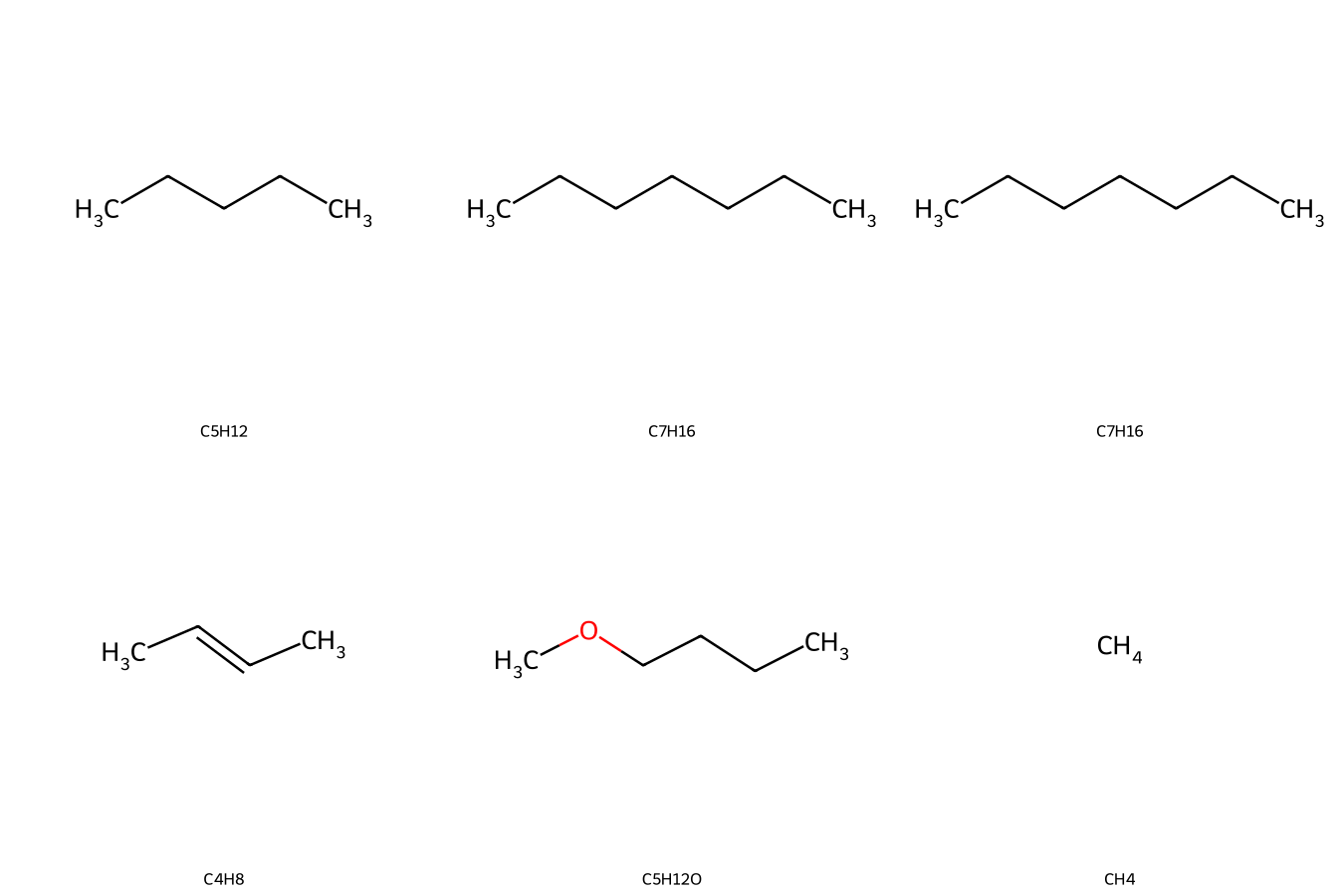}
    \caption{generated qm9 molecules}
    \label{fig:qm9_file}
  \end{subfigure}
  \hfill
  \begin{subfigure}[b]{0.48\textwidth}
    \centering
    \includegraphics[width=\textwidth]{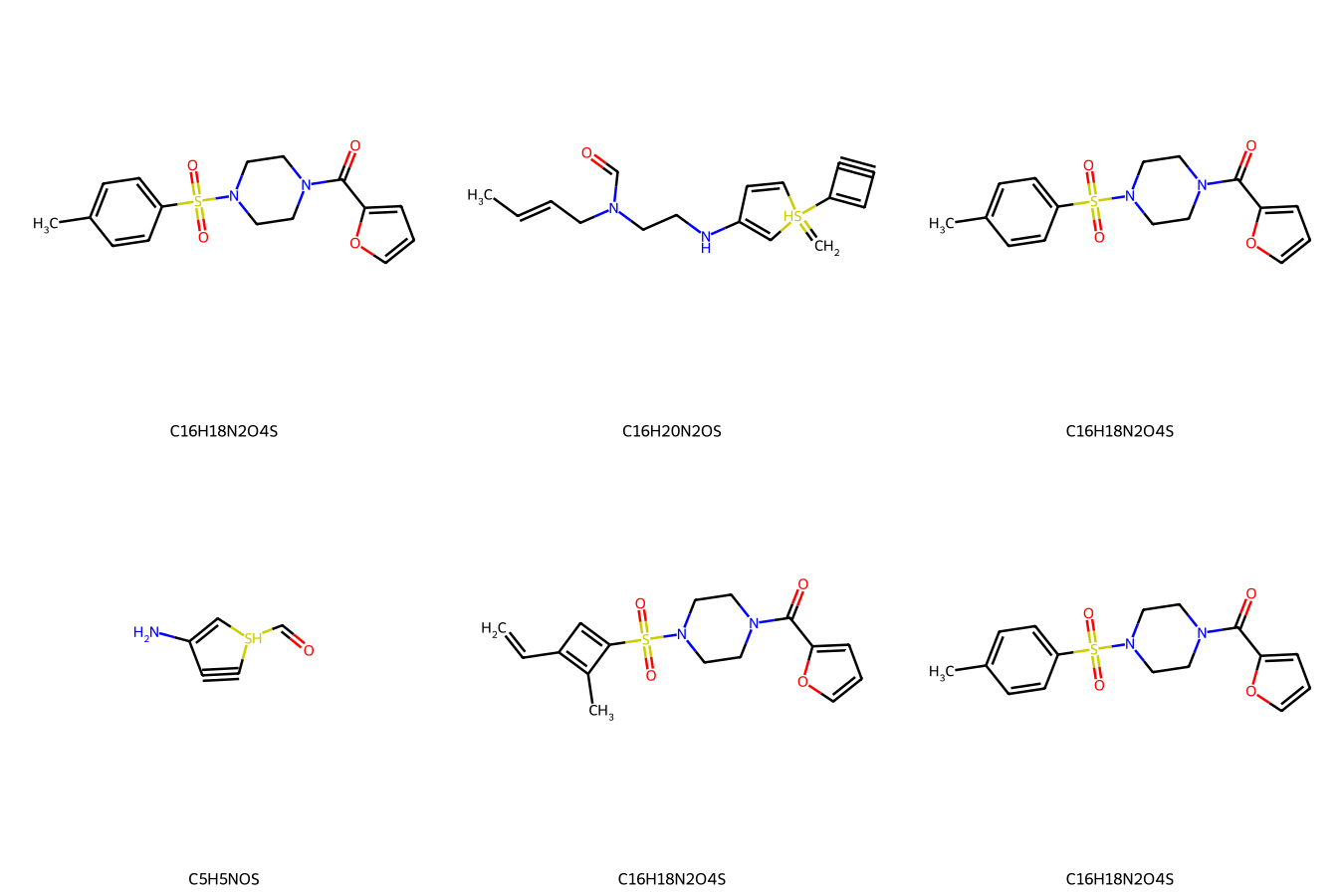}
    \caption{generated zinc molecules}
    \label{fig:zinc_file}
  \end{subfigure}
  \caption{Overview of molecular structure files generated by LoopChem across different chemical benchmark datasets.}
  \label{fig:loopchem_molecules}
\end{figure}

\section{Sampled Dataset Molecular Structures}
\label{sec:appendix_dataset_samples}

\begin{figure}[H]
  \centering
  \begin{subfigure}[b]{0.48\textwidth}
    \centering
    \includegraphics[width=\textwidth]{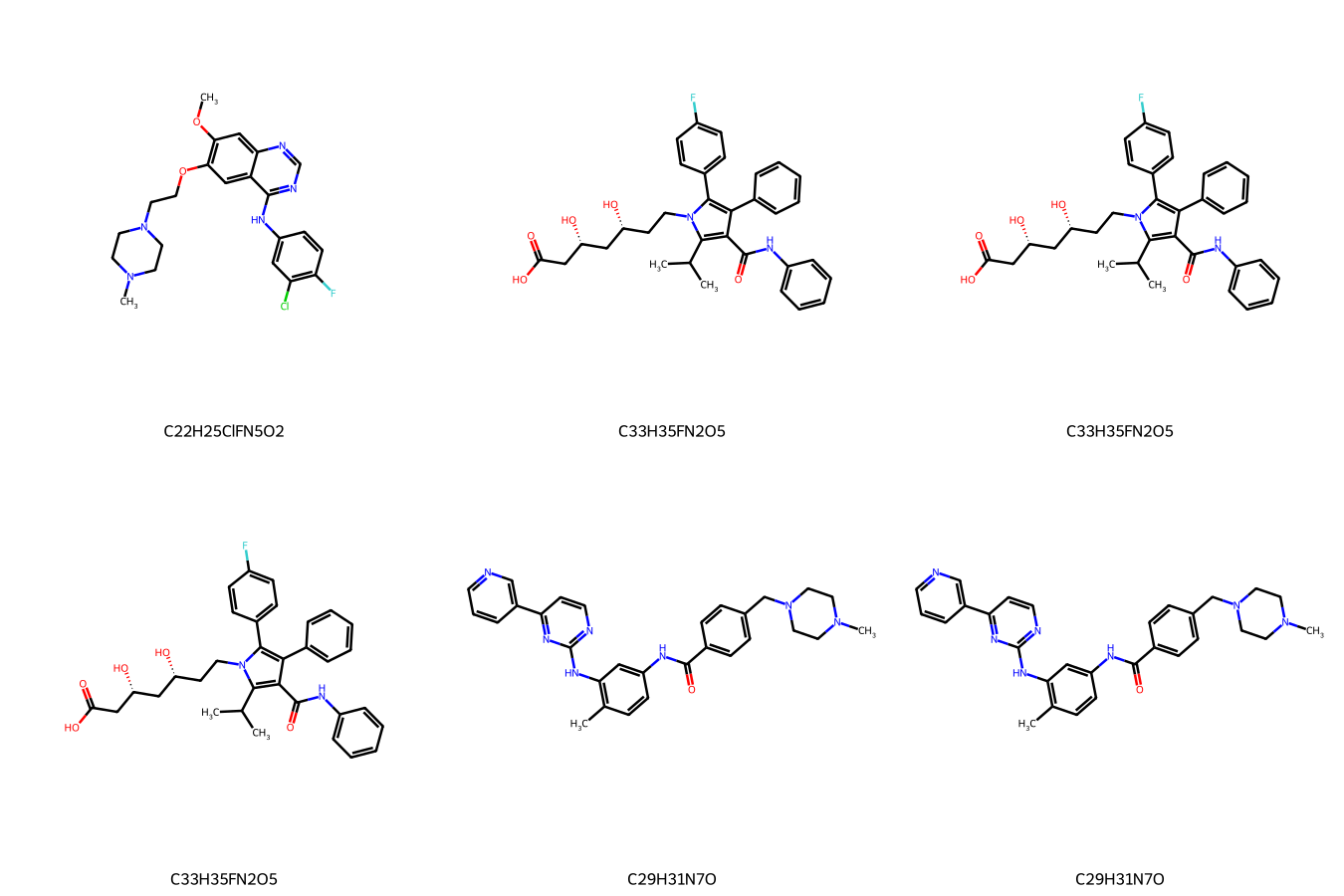}
    \caption{sampled chembl molecules}
    \label{fig:sample_chembl_file}
  \end{subfigure}
  \hfill
  \begin{subfigure}[b]{0.48\textwidth}
    \centering
    \includegraphics[width=\textwidth]{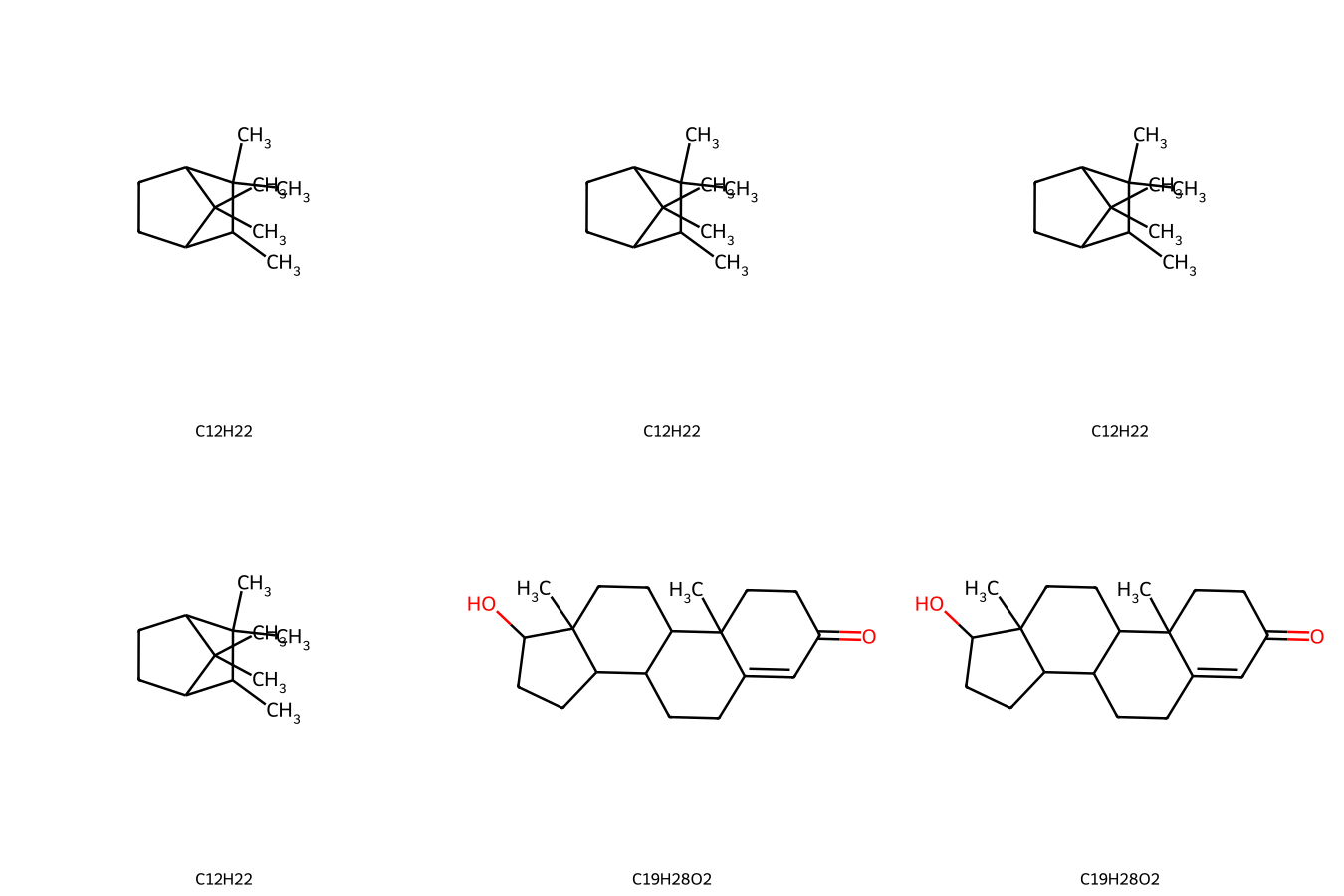}
    \caption{sampled coconut molecules}
    \label{fig:sample_coconut_file}
  \end{subfigure}
  
  \vskip\baselineskip
  
  \begin{subfigure}[b]{0.48\textwidth}
    \centering
    \includegraphics[width=\textwidth]{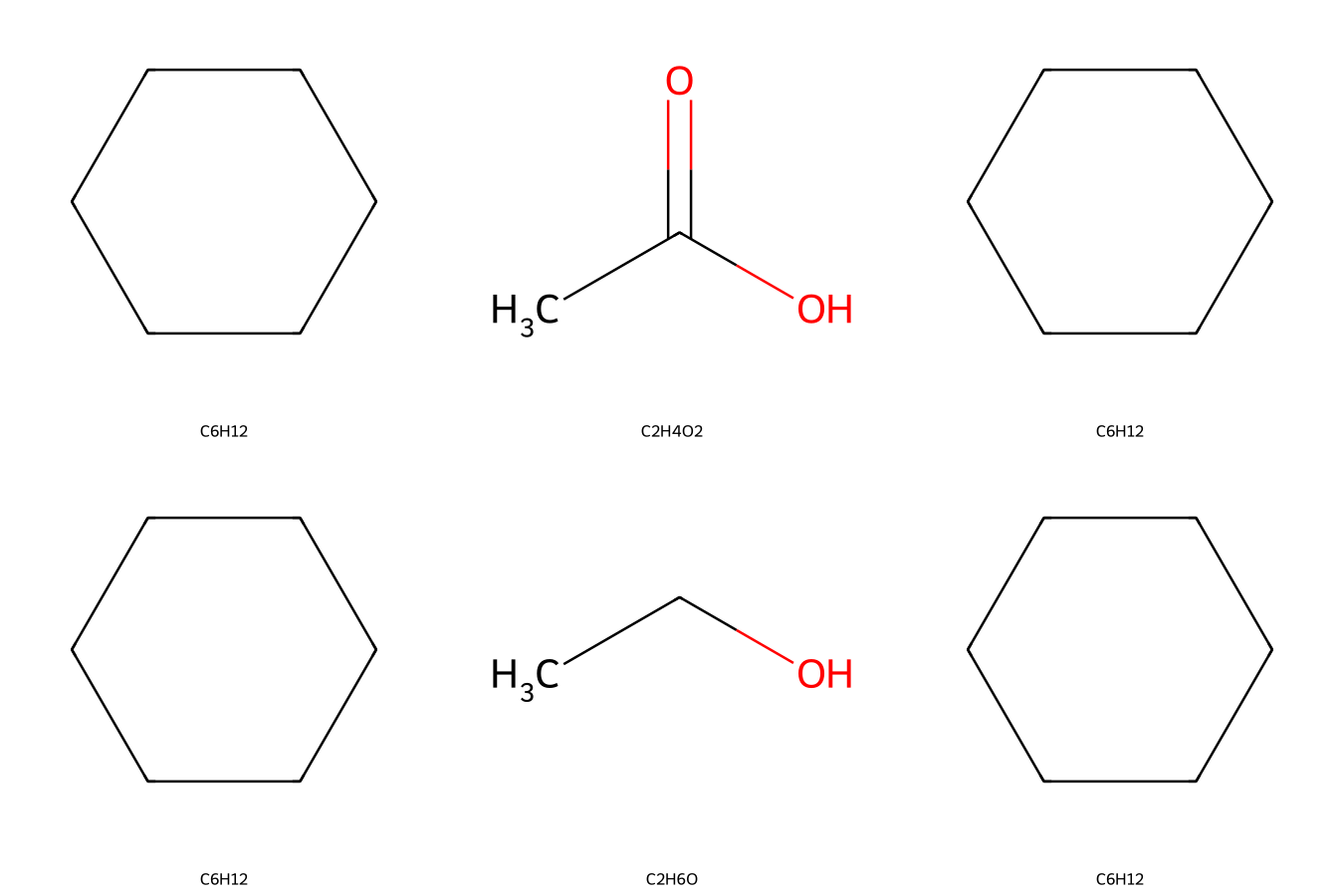}
    \caption{sampled qm9 molecules}
    \label{fig:sample_qm9_file}
  \end{subfigure}
  \hfill
  \begin{subfigure}[b]{0.48\textwidth}
    \centering
    \includegraphics[width=\textwidth]{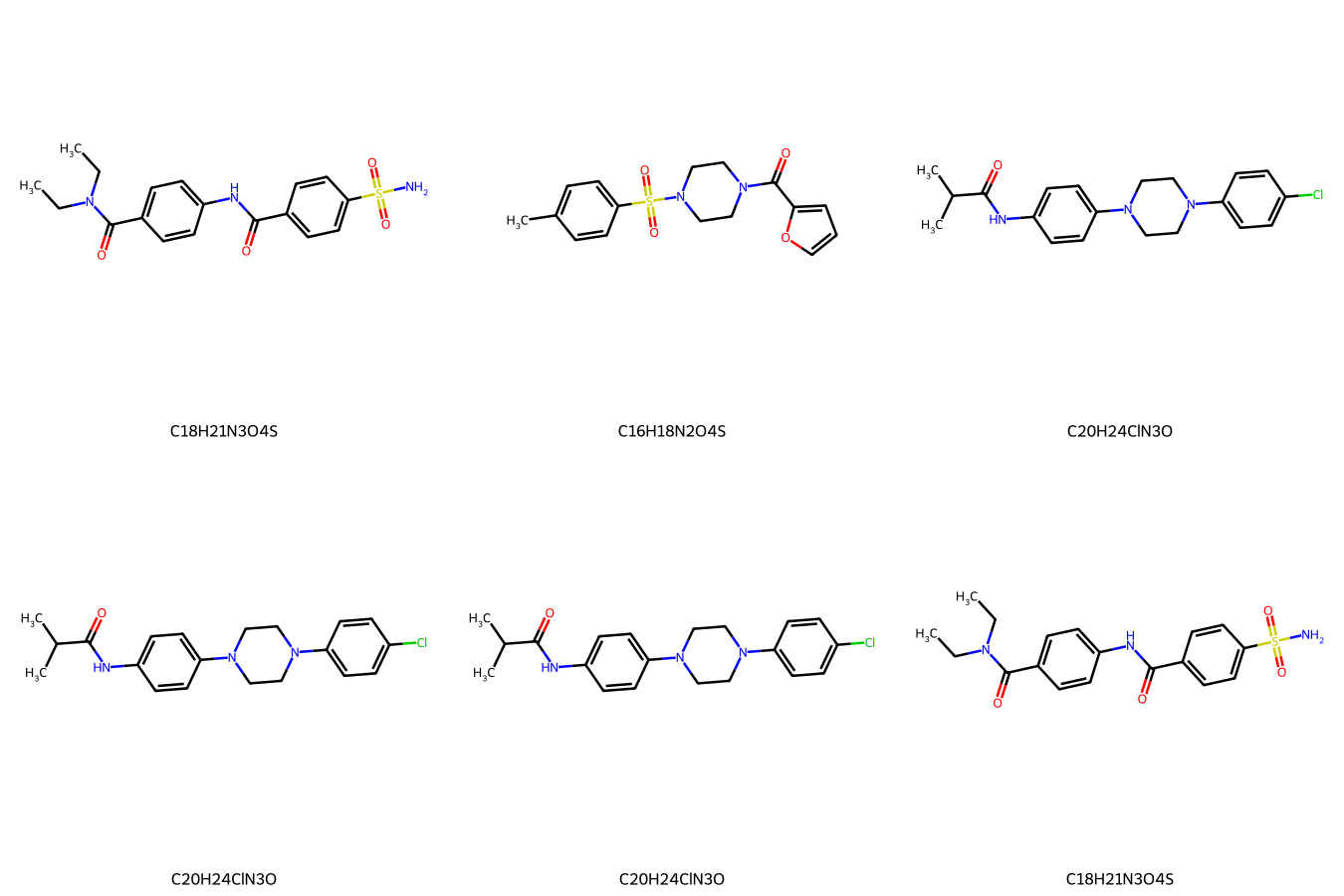}
    \caption{sampled zinc molecules}
    \label{fig:sample_zinc_file}
  \end{subfigure}
  \caption{Overview of ground-truth molecular structures sampled across different chemical benchmark datasets.}
  \label{fig:dataset_sampled_molecules}
\end{figure}

\end{document}